\documentclass[10pt,twocolumn]{article}

\usepackage[margin=0.75in,columnsep=0.25in]{geometry}
\usepackage[T1]{fontenc}
\usepackage[utf8]{inputenc}
\usepackage{lmodern}
\usepackage{microtype}
\usepackage{amsmath,amssymb}
\usepackage{graphicx}
\usepackage{booktabs}
\usepackage{algorithm}
\usepackage{algorithmic}
\usepackage[numbers,sort&compress]{natbib}
\usepackage[hidelinks,hyperfootnotes=false]{hyperref}
\usepackage{url}
\title{Exploiting Learned Routing Patterns for Efficient\\Mixture-of-Experts Inference}

\author{%
Deepak Kumar\\
Illinois Institute of Technology\\
Chicago, Illinois, USA\\
\texttt{dkumar15@hawk.illinoistech.edu}
\and
Divakar Kumar Yadav\\
University of Wisconsin-Milwaukee\\
Milwaukee, Wisconsin, USA\\
\texttt{dkyadav@uwm.edu}
\and
Tian Zhao\thanks{Corresponding author.}\\
University of Wisconsin-Milwaukee\\
Milwaukee, Wisconsin, USA\\
\texttt{tzhao@uwm.edu}
}

\date{}

\begin{document}

\twocolumn[
\begin{@twocolumnfalse}
\maketitle
\begin{abstract}
\noindent 
Mixture-of-Experts (MoE) models activate only a few experts per token, but their learned routers send far more tokens to some experts than to others. Under expert parallelism, GPUs that host popular experts become stragglers, and tokens routed to remote experts must cross the interconnect. Replicating hot experts addresses both problems at the cost of memory, yet when replication pays off is not well understood. We present ExpertScaler, a simple runtime policy that tracks per-layer expert load with an exponentially weighted moving average, replicates persistently hot experts within a memory budget, and dispatches tokens to local replicas, without changing the model or its routing decisions. We study it in two regimes, obtaining routing by applying each layer's router to token embeddings. Within one NVSwitch node, Mixtral-8x7B is mildly skewed, and the full policy removes at most 4.9\% of cross-GPU dispatches. Across two 8$\times$H100 nodes, with replicas selected from profiling batches and then held fixed, replication removes 48--72\% of DeepSeek-V3's cross-node transfers on real text and speeds up a stack of 10 routed-expert layers by up to 1.16$\times$ over GPUDirect-TCPXO and 1.89$\times$ over TCP. The replicas cost about 10--11~GB per GPU and repay their copy cost within 85--187 batches.
\end{abstract}

\noindent\textbf{Keywords:} Mixture-of-Experts, LLM inference, expert parallelism, expert replication, load balancing
\vspace{1.5em}
\end{@twocolumnfalse}
]

\section{Introduction}
\label{sec:intro}

Mixture-of-Experts (MoE) models~\cite{jacobs1991adaptive,shazeer2017outrageously} replace each feed-forward block with many expert networks and a learned router that activates only a few experts per token, so total parameters can grow much faster than per-token compute~\cite{fedus2022switch,jiang2024mixtral,deepseekai2024deepseekv3}. When such a model is served on several GPUs, the standard approach is \emph{expert parallelism} (EP): each GPU hosts a fixed subset of experts, and every token is shipped to the GPUs that host its selected experts through all-to-all communication. Serving stacks such as vLLM~\cite{kwon2023efficient} and SGLang~\cite{zheng2024sglang} use such static placement by default.

Static placement implicitly assumes that experts are equally popular. They are not: the router learns input-dependent preferences, so some experts receive far more tokens than others, and which experts are hot shifts with the workload~\cite{rajbhandari2022deepspeed,jiang2024mixtral,xue2024openmoe}. This has two costs. GPUs that host hot experts become stragglers that all other GPUs wait for, and tokens routed to experts on other devices must cross the interconnect, which is cheap within an NVSwitch node but expensive across nodes. Replicating hot experts on additional devices addresses both costs: it splits a hot expert's load and lets tokens use a nearby copy, at the price of memory that would otherwise hold KV cache (Figure~\ref{fig:expert_overwhelm}).

Replication is not new. DeepSeek's production deployment of DeepSeek-V3 duplicates high-load experts selected from online load statistics and refreshes this set periodically~\cite{deepseekai2024deepseekv3}, and the EPLB library~\cite{deepseek2025eplb} computes such placements. What is less well understood is \emph{when} replication pays off: how its benefit depends on the number of experts and on the interconnect, how much memory it costs, and how long an expert must stay hot to repay its copy. The question matters to anyone deploying large MoE models on GPU clusters: every replica occupies memory that would otherwise hold KV cache, so replicating where it does not help reduces serving capacity. This paper does not propose a new replication algorithm. ExpertScaler combines standard building blocks, and our contribution is a set of measurements of when such a policy pays off. Our contributions are:

\begin{figure*}[t]
\centering
\includegraphics[width=\textwidth]{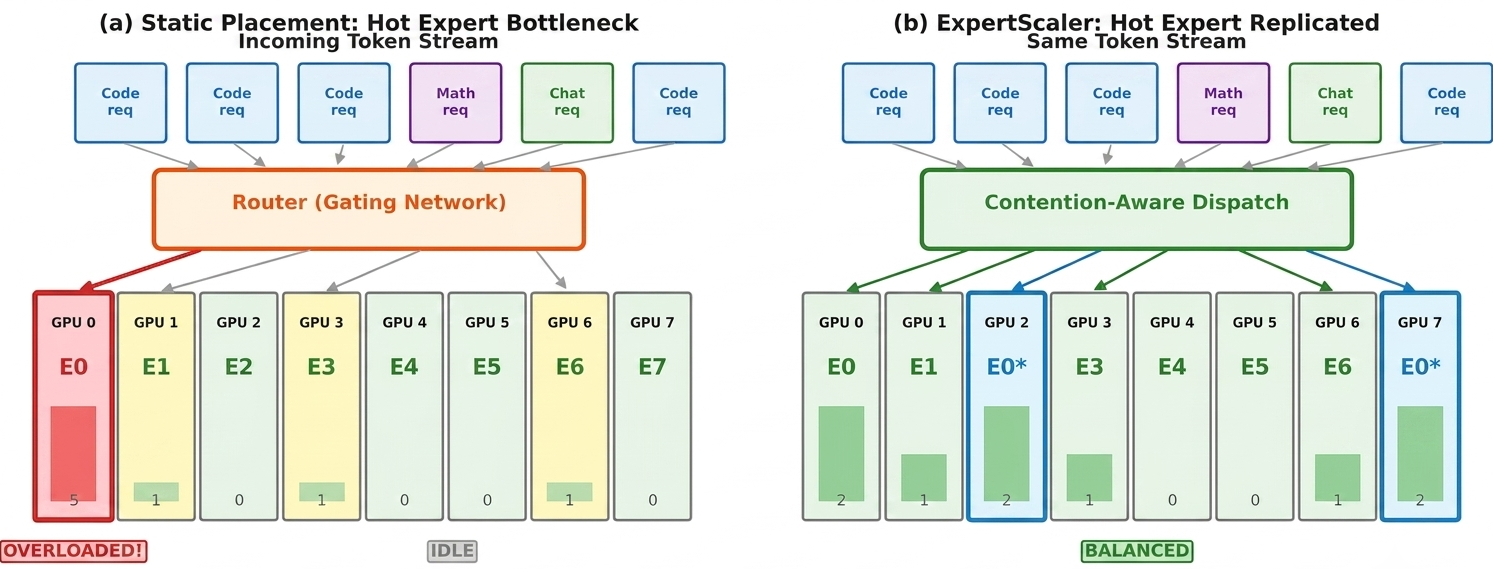}
\caption{Illustration. (a)~Under static placement, traffic concentrated on Expert~0 makes GPU~0 a straggler while other GPUs idle. (b)~ExpertScaler replicates the hot expert (E0*) on other GPUs, and dispatch spreads its tokens across the home GPU and the replicas.}
\label{fig:expert_overwhelm}
\end{figure*}

\begin{enumerate}
\item \textbf{A characterization of routing skew.} Profiling Mixtral-8x7B shows modest skew that varies across layers and workloads. Under the same proxy measurement, the 256-expert router of DeepSeek-V3 concentrates load far more strongly (mean Gini 0.62 vs.\ 0.18) (Section~\ref{sec:motivation}).
\item \textbf{ExpertScaler}, a simple runtime policy: load profiling with an exponentially weighted moving average, hysteresis-gated replication of hot experts under a memory budget, and dispatch that prefers local replicas while balancing load. It requires no model changes (Section~\ref{sec:design}).
\item \textbf{Measurements in two regimes} (Section~\ref{sec:evaluation}). Within one NVSwitch node, the full policy removes at most 4.9\% of Mixtral's cross-GPU dispatches. With genuine cross-node EP on DeepSeek-V3 (2$\times$8 H100) and fixed replicas, replication removes 48--72\% of cross-node transfers on real text and speeds up a stack of 10 routed-expert layers by up to 1.16$\times$ over GPUDirect-TCPXO and 1.89$\times$ over TCP (2.08$\times$ with more replicas). Gains grow with batch size, and the replicas repay their copy cost within 85--187 batches.
\end{enumerate}

\textbf{Scope.} Three properties of our measurements bound what they show. First, routing comes from applying each layer's router to token embeddings rather than to the hidden states of a full forward pass; on Mixtral, this proxy overstates skew. Second, the two-node runs select replicas once from profiling batches and then hold them fixed, so they measure the benefit of replication and local dispatch but not the online parts of the policy (EWMA updates, hysteresis, replica creation and removal). Third, timing covers the routed-expert part of 10 of DeepSeek-V3's 58 MoE layers, whereas memory is accounted for all 58 layers. We return to each in Section~\ref{sec:limitations}.

Within these bounds, the results indicate that replication is a regime-dependent optimization rather than a universal one. Its benefit is negligible when there are few experts and communication is cheap, and it becomes substantial when many fine-grained experts are spread over nodes joined by a slower network. Because the two regimes differ in model, interconnect, and level of measurement at once, they bracket the design space rather than isolate a single factor. The rest of the paper is organized as follows. Section~\ref{sec:motivation} reviews MoE inference under expert parallelism and characterizes routing skew. Section~\ref{sec:design} describes ExpertScaler's profiling, replication, and dispatch policies, including a simple payback criterion for replication. Section~\ref{sec:evaluation} evaluates the policy within one node and across two nodes and quantifies its memory and time costs. Sections~\ref{sec:related}--\ref{sec:conclusion} discuss related work, limitations, and conclusions.

\section{Background and Motivation}
\label{sec:motivation}

\subsection{MoE Inference with Expert Parallelism}

An MoE layer~\cite{vaswani2017attention,shazeer2017outrageously} contains $N$ expert networks $E_1,\dots,E_N$ and a router with weights $W_g \in \mathbb{R}^{N \times d}$. For a token $x$, the router selects the top-$k$ experts,
\begin{equation}
G(x) = \text{TopK}(\text{Softmax}(W_g \cdot x), k),
\end{equation}
and the layer returns the gate-weighted sum of their outputs,
\begin{equation}
y = \sum_{i \in G(x)} g_i(x) \cdot E_i(x).
\end{equation}
Mixtral-8x7B~\cite{jiang2024mixtral} has $N{=}8$ experts with $k{=}2$ in each of its 32 layers (47B parameters, 13B active per token). DeepSeek-V3~\cite{deepseekai2024deepseekv3} has 256 fine-grained routed experts plus one shared expert in each of its 58 MoE layers, selects $k{=}8$ experts with sigmoid, group-limited routing, and stores its 671B parameters in FP8.

Under EP, each of $P$ devices hosts $N/P$ experts per layer, and tokens are scattered to the devices that host their experts and the results are gathered back~\cite{lepikhin2021gshard,fedus2022switch}. Mixtral fits on one 8-GPU node, where NVSwitch connects every GPU pair. DeepSeek-V3's FP8 weights (671~GB) exceed the memory of one 8$\times$H100 node (640~GB), so it is served across nodes. DeepSeek itself uses EP for both prefilling and decoding~\cite{deepseekai2024deepseekv3}.

\subsection{Routing Skew in Practice}

We profiled Mixtral-8x7B-Instruct on 8$\times$H100 GPUs with HuggingFace Transformers in BF16, recording the router's top-2 choices in all 32 layers through forward hooks (greedy decoding, up to 64 new tokens per request). The workloads are 500 ShareGPT prompts and, for coding, math, and chat, ten hand-written prompts per domain issued five times each. We measure skew with the Gini coefficient~\cite{gini1912} of each layer's expert-load distribution (0 = uniform, 1 = all load on one expert).

\begin{table}[t]
\centering
\caption{Routing skew in Mixtral-8x7B from full-model profiling. Coding, math, and chat use ten prompts per domain, each issued five times. Top expert share: uniform routing gives 12.5\%. Load CV: per-GPU load under static placement.}
\label{tab:profiling}
\small
\renewcommand{\arraystretch}{1.15}
\setlength{\tabcolsep}{4.5pt}
\begin{tabular}{@{}lrrrr@{}}
\toprule
\textbf{Metric} & \textbf{ShareGPT} & \textbf{Coding} & \textbf{Math} & \textbf{Chat} \\
\midrule
Gini, layer mean & 0.065 & 0.149 & 0.112 & 0.090 \\
Gini, max layer & 0.169 & 0.270 & 0.167 & 0.148 \\
Top expert share & 12.7\% & 13.8\% & 13.4\% & 13.1\% \\
Load CV & 1.5\% & 5.1\% & 4.3\% & 3.2\% \\
\bottomrule
\end{tabular}
\end{table}

\begin{figure}[t]
\centering
\includegraphics[width=\columnwidth]{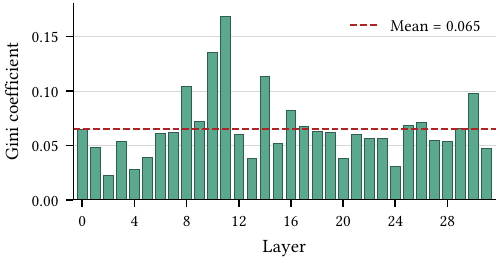}
\caption{Per-layer routing Gini of Mixtral-8x7B on ShareGPT (full-model profiling). Dashed line: mean (0.065).}
\label{fig:gini}
\end{figure}

\textbf{Skew is modest on Mixtral but varies by layer and workload.} With 8 experts and top-2 routing, the most popular expert receives at most 13.8\% of all assignments, and per-GPU load under static placement varies by 1.5--5.1\% (coefficient of variation, CV) (Table~\ref{tab:profiling}). Skew differs across layers (Figure~\ref{fig:gini}): on ShareGPT, per-layer Gini ranges from 0.02 to 0.17, and the most skewed layers lie in the middle of the network (layers 10--11) rather than at its end. It also differs across workloads: the coding prompts produce 2.3$\times$ the mean Gini of ShareGPT (0.149 vs.\ 0.065).

\textbf{Skew is much higher for DeepSeek-V3.} Running DeepSeek-V3's complete forward pass across both nodes is beyond our prototype, so to compare the two models under one procedure we apply each layer's router to the token embeddings of our four evaluation datasets (Section~\ref{sec:setup}) and average the per-layer Gini over layers and datasets. This proxy gives 0.18 for Mixtral (0.14--0.20 across datasets) and 0.62 for DeepSeek-V3 (0.57--0.63) (Tables~\ref{tab:mixtral} and~\ref{tab:v3_text}). For Mixtral, the proxy value is higher than full-model profiling (0.07--0.15), so the proxy overstates absolute skew, and the same may hold for DeepSeek-V3, whose training used auxiliary-loss-free load balancing~\cite{deepseekai2024deepseekv3}. The comparison is also not controlled: besides the number of experts (8 vs.\ 256), the models differ in top-$k$ (2 vs.\ 8), gating function, and training. We therefore read the gap as evidence that fine-grained MoEs such as DeepSeek-V3 offer the larger opportunity for replication, not as a measured law that skew grows with expert count.

\textbf{Do hot experts persist?} Replication pays off only if an expert stays hot long enough to amortize its copy (Section~\ref{sec:cost}). Our evidence here is indirect. On ShareGPT, per-request expert activation counts are positively but weakly correlated across consecutive requests (lag-1 autocorrelation 0.267); on the coding, math, and chat prompts the correlation is negative. At production scale, DeepSeek refreshes its set of replicated experts only periodically (e.g., every 10 minutes)~\cite{deepseekai2024deepseekv3}, which suggests that hot sets are stable on the scale of minutes in that deployment. We do not measure hot-set persistence directly (Section~\ref{sec:limitations}).

\section{ExpertScaler}
\label{sec:design}

ExpertScaler is a policy layer for EP inference engines. Our prototype implements it in Python on top of PyTorch. It acts at two time scales: once per \emph{profiling window} (a fixed number of batches; one batch in our single-node experiments) it decides which experts to replicate, and for every batch it decides which GPU serves each token. All decisions are made per MoE layer. We call an additional copy of an expert a \emph{replica}; the expert's original location is its \emph{home}. None of the building blocks below is new: EWMA load tracking, hysteresis, and locality-aware dispatch are standard, and DeepSeek's deployment and EPLB already replicate hot experts~\cite{deepseekai2024deepseekv3,deepseek2025eplb}.

\subsection{Profiling Expert Load}

For each layer, let $c_t(e)$ be the fraction of the expert assignments in batch~$t$ that go to expert~$e$, so that $\sum_e c_t(e) = 1$. ExpertScaler tracks an exponentially weighted moving average (EWMA),
\begin{equation}
H_t(e) = \alpha \cdot c_t(e) + (1{-}\alpha) \cdot H_{t-1}(e),
\end{equation}
with $\alpha = 0.3$, so the average reflects roughly the last $1/\alpha \approx 3$ windows. The layer mean $\bar{H}$ is $1/N$. Within a node, ExpertScaler also counts how often two experts are selected by the same token, $C(e_i, e_j)$, and uses these counts to place replicas.

\subsection{Replicating Hot Experts}

An expert is \emph{hot} when $H(e) > 1.3\,\bar{H}$ and \emph{cold} when $H(e) < 0.7\,\bar{H}$. To avoid reacting to short bursts, ExpertScaler adds a replica of an expert only after it has been hot for $W = 5$ consecutive windows (one more replica per window while it stays hot), and removes a replica only after $W$ consecutive cold windows (Algorithm~\ref{alg:replication}). Replicas must fit a per-GPU memory budget $B$: the HBM that remains after the base weights and a reserve for KV cache and activations. Within a node, a replica goes to the GPU, other than the expert's home, whose hosted experts are most often co-selected with it, breaking ties toward GPUs that hold fewer replicas. Across two nodes, it goes to the node that does not own the expert. The thresholds (a $\pm$30\% band around the mean), $W$, and $\alpha$ are simple defaults that we did not tune.

\begin{algorithm}[t]
\caption{Replication decision for one MoE layer, run once per profiling window}
\label{alg:replication}
\begin{algorithmic}[1]
\REQUIRE heat $H$, co-selection counts $C$, memory budget $B$
\STATE update hot/cold streaks: $H(e) > 1.3\bar{H}$ / $H(e) < 0.7\bar{H}$
\FOR{each $e$ hot for $\geq W$ consecutive windows}
    \STATE $g^* \leftarrow \arg\max_{g \,\not\ni\, e} \sum_{e' \in g} C(e,e')$
    \IF{$M^{\text{rep}}_{g^*} + \text{size}(e) \leq B$}
        \STATE copy $e$ to $g^*$
    \ENDIF
\ENDFOR
\FOR{each replicated $e$ cold for $\geq W$ consecutive windows}
    \STATE drop the replica of $e$ with the lowest co-selection score
\ENDFOR
\end{algorithmic}
\end{algorithm}

\textbf{When does replication pay off?} Copying expert $e$ costs $t_{\text{copy}}(e) = \text{size}(e)/\text{BW}_{\text{copy}}$ once, whereas every subsequent batch saves some time $\Delta t(e)$ in communication and straggler waiting. Replication therefore pays off if $e$ stays hot for more than
\begin{equation}
R^*(e) = \frac{t_{\text{copy}}(e)}{\Delta t(e)}
\label{eq:payback}
\end{equation}
batches. Both terms are times, so $R^*$ is a number of batches. Instead of estimating $\Delta t$ online, ExpertScaler uses the hysteresis window to ignore short bursts, and we measure $R^*$ directly (Section~\ref{sec:cost}).

\subsection{Dispatching Tokens to Replicas}

When an expert is held by several GPUs (its home and its replicas), each token assigned to it is sent to
\begin{equation}
g^* = \arg\min_{g \in \text{hosts}(e)} \; Q_g + \delta \cdot L_{g,g_{\text{src}}},
\label{eq:dispatch}
\end{equation}
where $Q_g$ is the number of tokens already assigned to GPU~$g$ in the current batch, $L_{g,g_{\text{src}}}$ is 1 if $g$ differs from the token's source GPU and 0 otherwise, and $\delta$ is a locality penalty expressed in tokens, so that both terms are token counts. We use $\delta = 1$, the smallest penalty that breaks ties toward locality: a token stays on its own GPU unless that GPU is more than one token busier than a remote host. Without replicas, dispatch reduces to standard EP. With two nodes and one copy of each replicated expert per node, it reduces to using the local copy.

\section{Evaluation}
\label{sec:evaluation}

We ask three questions. How much does replication change dispatch for an 8-expert model within one NVSwitch node? How much does it speed up a 256-expert model across nodes, and how does that depend on the interconnect, the batch size, and the number of replicas? What does it cost in memory, and how quickly does it pay off?

\begin{table*}[t]
\centering
\caption{Mixtral-8x7B within one NVSwitch node (dispatch level, 128 tokens per batch). Gini: routing proxy (Section~\ref{sec:motivation}). Local: share of expert assignments served on the token's own \emph{GPU}. Load CV: coefficient of variation of per-GPU load.}
\label{tab:mixtral}
\normalsize
\renewcommand{\arraystretch}{1.15}
\setlength{\tabcolsep}{12pt}
\begin{tabular}{@{}lccccc@{}}
\toprule
 & & & \textbf{Local} & \textbf{Transfer} & \textbf{Load} \\
\textbf{Workload} & \textbf{Gini} & \textbf{Replicas} & \textbf{(\%)} & \textbf{red.} & \textbf{CV (\%)} \\
\midrule
Coding   & 0.20 & 99 & 12.6$\to$16.9 & 4.9\% & 7.8$\to$7.4 \\
Math     & 0.19 & 81 & 12.2$\to$15.5 & 3.8\% & 8.0$\to$6.0 \\
Chat     & 0.19 & 94 & 12.5$\to$16.7 & 4.9\% & 8.0$\to$7.5 \\
ShareGPT & 0.14 & 48 & 12.5$\to$14.1 & 1.8\% & 4.7$\to$4.4 \\
\bottomrule
\end{tabular}
\end{table*}

\begin{table*}[t]
\centering
\caption{DeepSeek-V3 on two nodes with real text (256 tokens per step). Each node replicates the hot experts ($>$1.3$\times$ the layer mean) owned by the other node; replicas are then held fixed. Local: share of assignments served on the token's own \emph{node}. Speedup of the 10-layer routed-expert stack over static EP (mean of 15 timed steps; median CV across configurations 2.5\%). Routing metrics are from the TCPXO run. In the TCP run, coding had 33 replicas per layer and 45\% fewer transfers.}
\label{tab:v3_text}
\normalsize
\renewcommand{\arraystretch}{1.15}
\setlength{\tabcolsep}{12pt}
\begin{tabular}{@{}lcccccc@{}}
\toprule
 & & \textbf{Replicas} & \textbf{Local} & \textbf{Transfer} & \multicolumn{2}{c}{\textbf{Speedup}} \\
\cmidrule(l){6-7}
\textbf{Workload} & \textbf{Gini} & \textbf{/layer} & \textbf{(\%)} & \textbf{red.} & \textbf{TCPXO} & \textbf{TCP} \\
\midrule
Coding   & 0.63 & 34 & 54$\to$76 & 48\% & 1.16$\times$ & 1.52$\times$ \\
Math     & 0.63 & 32 & 54$\to$78 & 53\% & 1.10$\times$ & 1.62$\times$ \\
Chat     & 0.63 & 31 & 54$\to$83 & 62\% & 1.12$\times$ & 1.59$\times$ \\
ShareGPT & 0.57 & 35 & 54$\to$87 & 72\% & 1.14$\times$ & 1.89$\times$ \\
\midrule
Average  & 0.62 & 33 & 54$\to$81 & 59\% & 1.13$\times$ & 1.65$\times$ \\
\bottomrule
\end{tabular}
\end{table*}

\subsection{Setup}
\label{sec:setup}

\textbf{Single node.} One DGX node with 8$\times$H100 80GB GPUs connected by NVSwitch. Mixtral-8x7B (BF16) is placed with expert $i$ of every layer on GPU $i$. Because NVLink makes cross-GPU dispatch cheap, we evaluate this setting at the dispatch level: we apply Mixtral's 32 routers to token embeddings of the four datasets below, pass the resulting assignments through ExpertScaler's full policy (Section~\ref{sec:design}: EWMA profiling, hysteresis, co-selection placement, and dispatch with $\delta = 1$), and record where each assignment is served, with tokens originating round-robin across GPUs. Each profiling window is one batch of 128 tokens. Replicas are chosen during 10 windows and then held fixed, and metrics are averaged over three batches of 128 tokens. Although full-model traces exist for Mixtral (Table~\ref{tab:profiling}), we use the embedding proxy here so that both models are evaluated under the same procedure. Since the proxy overstates Mixtral's skew, the dispatch gains we report are likely an upper bound.

\textbf{Two nodes.} Two Google Cloud A3 Mega nodes~\cite{google_a3mega}, each with 8$\times$H100 80GB GPUs, connected either by GPUDirect-TCPXO or by plain TCP sockets. DeepSeek-V3's 256 routed experts are split by parity between the nodes, and one EP rank per node drives that node's 8 GPUs. A timed step runs a stack of 10 of the 58 MoE layers (evenly strided). Each layer runs the real router, the routed-expert networks (FP8 weights dequantized to FP16), an \texttt{all\_to\_all} that sends tokens to the node owning their experts, the remote expert computation, and an \texttt{all\_to\_all} that returns the results. Attention and the shared expert are omitted because replication does not affect them. From the measured bytes and times at 256 tokens per step, the effective all-to-all bandwidth between the two ranks is about 9~GB/s over TCPXO and 1.5~GB/s over TCP. On each node, the replicas are the experts owned by the other node that are hot in 8 profiling batches (load above 1.3$\times$ the layer mean, Table~\ref{tab:v3_text}) or among the $n$ most loaded (Table~\ref{tab:v3_sweep}). They are selected once and then held fixed. This is a one-shot version of the hot rule of Section~\ref{sec:design}: the 8 profiling batches take the place of the online hot streak, and because no replica is ever removed, the $W$-window hysteresis, which guards against adding and removing replicas in response to short bursts, plays no role. With two nodes, placement is trivial and dispatch uses the local copy, so these runs exercise replication and locality but not the within-node placement and balancing of Section~\ref{sec:design}. We report the mean of 15 timed steps after 5 warm-up steps. The median coefficient of variation across all timed configurations is 2.5\% (at most 7.1\%, except 24\% for one TCP baseline), so speedups within a few percent of 1.0$\times$ are not distinguishable from no change.

\textbf{Inputs and baseline.} Real text comes from HumanEval~\cite{chen2021humaneval} (coding), GSM8K~\cite{cobbe2021gsm8k} (math), Anthropic HH-RLHF~\cite{bai2022hhrlhf} (chat), and ShareGPT, tokenized with each model's tokenizer and mapped through its embedding table. The replication-degree study on DeepSeek-V3 uses Gaussian inputs, which produce less skewed routing than real text (Gini 0.37 vs.\ 0.62), so it shows the effect of replication degree under milder skew. The baseline is the same setup with static placement and no replicas, i.e., standard EP.

\subsection{Single Node: Mixtral-8x7B}

Replication changes Mixtral's dispatch only slightly (Table~\ref{tab:mixtral}). The replicator creates 48--99 replicas across the 32 layers. This raises the share of assignments served on the token's own GPU from 12.5\% to 14.1--16.9\%, removes 1.8--4.9\% of cross-GPU dispatches, and lowers the CV of per-GPU load by 5--24\%. Two factors limit the effect. With 8 experts and top-2 routing, routing is far less skewed than for DeepSeek-V3 (proxy Gini 0.14--0.20 vs.\ 0.57--0.63), so few experts are hot enough to qualify, and each replica relieves only its own expert's excess load. And within an NVSwitch node, cross-GPU dispatch is inexpensive. We therefore do not expect significant wall-clock gains in this regime and measure the time of the routed-expert stack across nodes, where communication is costly.

\begin{table*}[t]
\centering
\caption{DeepSeek-V3: speedup of the routed-expert stack by number of replicated experts and batch size (Gaussian inputs, mean Gini 0.37). Replicating the $n$ most-loaded experts of a layer copies the roughly $n/2$ of them that a node does not own. Memory: replica memory per GPU for all 58 MoE layers in FP8 (timing covers 10 layers).}
\label{tab:v3_sweep}
\small
\renewcommand{\arraystretch}{1.15}
\setlength{\tabcolsep}{4.5pt}
\begin{tabular}{@{}cccccccccc@{}}
\toprule
\textbf{Hottest} & \textbf{Replicas} & \textbf{Memory} & \textbf{Transfer} & \multicolumn{3}{c}{\textbf{TCPXO speedup}} & \multicolumn{3}{c}{\textbf{TCP speedup}} \\
\cmidrule(lr){5-7} \cmidrule(l){8-10}
$n$ & \textbf{/layer} & \textbf{/GPU} & \textbf{red.} & 64 tok. & 128 tok. & 256 tok. & 64 tok. & 128 tok. & 256 tok. \\
\midrule
16 & 8  & 2.5 GB  & 36\% & 1.04$\times$ & 1.09$\times$ & 1.14$\times$ & 1.16$\times$ & 1.27$\times$ & 1.30$\times$ \\
32 & 16 & 5.0 GB  & 52\% & 1.02$\times$ & 1.08$\times$ & 1.15$\times$ & 1.20$\times$ & 1.32$\times$ & 1.41$\times$ \\
64 & 31 & 10.0 GB & 73\% & 0.99$\times$ & 1.05$\times$ & 1.14$\times$ & 1.37$\times$ & 1.61$\times$ & 1.85$\times$ \\
96 & 48 & 15.4 GB & 78\% & 1.01$\times$ & 1.03$\times$ & 1.16$\times$ & 1.42$\times$ & 1.73$\times$ & 2.08$\times$ \\
\bottomrule
\end{tabular}
\end{table*}

\subsection{Component Check}
\label{sec:ablation}

\begin{table}[t]
\centering
\caption{Component check on Mixtral-8x7B (coding, 128 tokens per batch, dispatch level). Cross-GPU: cross-GPU dispatches per batch, summed over the 32 layers. The profiler and unused replicas do not change dispatch, so the two middle rows equal the baseline by construction and were not run separately.}
\label{tab:ablation}
\footnotesize
\renewcommand{\arraystretch}{1.15}
\setlength{\tabcolsep}{2pt}
\begin{tabular}{@{}lcccc@{}}
\toprule
\textbf{Configuration} & \textbf{Cross-GPU} & \textbf{Local} & \textbf{CV (\%)} & \textbf{$\Delta$CV} \\
\midrule
Baseline (static) & 7158 & 12.6\% & 7.8 & n/a \\
+ Profiler & 7158 & 12.6\% & 7.8 & 0.0\% \\
+ Profiler + Replication & 7158 & 12.6\% & 7.8 & 0.0\% \\
ExpertScaler (full) & \textbf{6808} & \textbf{16.9\%} & \textbf{7.4} & \textbf{$-$5.4\%} \\
\bottomrule
\end{tabular}
\end{table}

Table~\ref{tab:ablation} adds ExpertScaler's components one at a time on Mixtral with the coding workload. It is a consistency check rather than a full ablation. The profiler only observes routing, so on its own it changes nothing. Replicas alone change nothing either, because without the dispatcher every token still goes to its expert's home GPU. Replication takes effect only when the dispatcher sends tokens to local copies. Cross-GPU dispatches then fall by 4.9\% (from 7158 to 6808 per batch), the share of assignments served locally rises from 12.6\% to 16.9\% (1.34$\times$), and the CV of per-GPU load drops by 5.4\%. The table therefore shows only that replicas have an effect when dispatch uses them. Because the two middle rows were not measured, it does not isolate the contribution of the particular profiling and replication rules (the EWMA, the thresholds, hysteresis, or co-selection placement) from replication in general. A control that replicates the same number of randomly chosen or simply most-loaded experts would be needed for that.

\subsection{Two Nodes: DeepSeek-V3}

\textbf{Real workloads.} Table~\ref{tab:v3_text} applies the hot-expert threshold to real text. Each layer has 61--68 hot experts, of which the 31--35 owned by the other node are replicated on each node. This raises the share of assignments served on the token's own node from 54\% to 76--87\% and removes 48--72\% of cross-node transfers. The routed-expert stack becomes 1.52--1.89$\times$ faster over TCP and 1.10--1.16$\times$ faster over TCPXO. These runs exercise replication and local dispatch with fixed replicas; the online parts of the policy are not involved (Section~\ref{sec:setup}).

\textbf{Where the time goes.} The speedup comes from communication. Over TCP, all-to-all time falls from 170--184~ms to 63--94~ms per step, while expert computation changes by at most 12\%. Over TCPXO, all-to-all accounts for only 25--30~ms of an 88--102~ms step, so even large reductions in transfers yield smaller speedups.

\textbf{Batch size and number of replicas.} Table~\ref{tab:v3_sweep} varies both. Gains grow with batch size: with 48 replicas per layer, the speedup over TCP rises from 1.42$\times$ at 64 tokens to 2.08$\times$ at 256 tokens, because larger batches move more bytes per all-to-all, so communication takes a larger share of the step (46\% of the baseline step at 64 tokens, 66\% at 256). More replicas remove more transfers with diminishing returns: 8 replicas per layer already remove 36\% of the transfers and 31 copies remove 73\%. Over TCPXO, where steps are compute-dominated, the additional expert computations on each node offset the savings at 64 tokens: the speedups of 0.99--1.04$\times$ are within measurement noise, so replication neither helps nor hurts there. At 256 tokens the speedup is 1.14--1.16$\times$ for every replication degree.

\textbf{From the stack to a full step.} Replication speeds up only the routed-expert part of a step. If that part takes a fraction $f$ of a full decode step and becomes $S$ times faster, the step becomes $1/((1-f)+f/S)$ times faster. We do not measure $f$. For illustration, the average real-text speedup over TCP ($S = 1.65$) would give 1.25$\times$ for $f = 0.5$ and 1.13$\times$ for $f = 0.3$; over TCPXO ($S = 1.13$) it would give 1.06$\times$ for $f = 0.5$.

\subsection{Cost of Replication}
\label{sec:cost}

\textbf{Memory.} Stored in FP8 like the base weights, a DeepSeek-V3 expert occupies 44~MB. The 31--35 replicas per layer of the real-text policy amount to 9.9--11.0~GB per GPU over all 58 MoE layers, on top of about 42~GB of base weights per GPU across 16 GPUs. This leaves roughly 27~GB of each 80~GB GPU for KV cache and activations. Table~\ref{tab:v3_sweep} lists the memory for other replication degrees (2.5--15.4~GB). Replication is therefore affordable at this scale, but not free: the budget $B$ bounds how much KV capacity it may take. We do not measure how the reduced KV capacity affects batch size or throughput.

\textbf{Payback.} We compute $R^*$ (Eq.~\ref{eq:payback}) from the measured per-step savings, conservatively assuming that replicas are fetched over the inter-node link at its measured effective bandwidth (our prototype loads them from host memory, which is faster). For the real-text policy, $R^*$ is 85--187 batches across both interconnects. Across the replication degrees of Table~\ref{tab:v3_sweep}, it is 26--138 batches at 256 tokens. A hot set that persists for a few hundred batches thus repays its copy cost. In time, a step of the 10-layer stack takes 88--102~ms over TCPXO and a few tenths of a second over TCP, so the payback corresponds to roughly 10--50~s of routed-expert execution. A complete step, with all 58 MoE layers and attention, is longer, which lengthens the payback in wall-clock time by the same factor while leaving it unchanged in batches. We compare this with the minutes-long refresh interval of DeepSeek's deployment~\cite{deepseekai2024deepseekv3}, but we do not measure how long hot sets persist in our workloads.

\textbf{Profiling.} Load statistics are consumed only once per profiling window, so collecting them can be amortized. Our Python prototype updates them synchronously, at 0.79~ms per layer per batch on the CPU. Profiling is excluded from the timed steps above, which hold replicas fixed, so the reported speedups do not include this overhead. A production implementation would accumulate per-layer expert counts on the GPU and read them once per window.

\section{Related Work}
\label{sec:related}

\textbf{MoE models and routing.} MoE layers~\cite{jacobs1991adaptive,shazeer2017outrageously} were scaled up by GShard~\cite{lepikhin2021gshard}, Switch Transformers~\cite{fedus2022switch}, GLaM~\cite{du2022glam}, and ST-MoE~\cite{zoph2022stmoe}. DeepSeekMoE~\cite{dai2024deepseekmoe} introduced the fine-grained experts used in DeepSeek-V2 and V3~\cite{deepseekai2024deepseekv2,deepseekai2024deepseekv3}. Balanced routing schemes~\cite{lewis2021base,roller2021hash,zhou2022expertchoice} and DeepSeek-V3's auxiliary-loss-free balancing reduce imbalance during training, but inference-time load still depends on the workload. Prior analyses characterized expert activation offline~\cite{rajbhandari2022deepspeed,huang2024moedeployment,xue2024openmoe}.

\textbf{Load balancing by replication.} FasterMoE~\cite{he2022fastermoe} shadows popular experts during training, and Lina~\cite{li2023lina} uses expert popularity to schedule resources at inference time. DeepSeek-V3's deployment replicates high-load experts selected from online statistics~\cite{deepseekai2024deepseekv3}, and EPLB~\cite{deepseek2025eplb} computes replica placements from load estimates. ExpertScaler follows the same principle with a simple online policy, and contributes measurements of when replication pays off across expert counts and interconnects.

\textbf{Dynamic placement in MoE training.} Training systems also adapt expert placement to load. FlexMoE~\cite{nie2023flexmoe} dynamically adjusts how experts are replicated and placed across devices as routing changes during training. SmartMoE~\cite{zhai2023smartmoe} combines an offline choice of parallelization strategy with online adjustment of expert placement. Lazarus~\cite{wu2024lazarus} replicates experts adaptively to keep MoE training resilient to GPU failures. These systems target training, where routing drifts as the router learns and placement can be updated between iterations. Inference has a fixed router but workload-dependent traffic, and replicas compete with KV cache for memory.

\textbf{Replica sizing and placement.} Recent work refines how many replicas to create and where to put them. CRAFT~\cite{zhao2026craft} observes that existing replication schemes often over-replicate and allocates replicas per layer under a fixed memory budget according to their estimated benefit. ExFlow~\cite{yao2024exflow} instead exploits affinity between the experts that a token selects in consecutive layers to place experts so that fewer tokens leave their GPU, without creating replicas. These approaches are complementary to ours. ExpertScaler does not propose a new placement optimizer. Instead, it asks under which conditions (expert count, interconnect bandwidth, batch size, and replication degree) replication is worth its memory and copy cost at all. Our finding that additional replicas yield diminishing reductions in transfers (Table~\ref{tab:v3_sweep}) is consistent with CRAFT's observation that many replicas contribute little.

\textbf{MoE serving.} vLLM~\cite{kwon2023efficient} and SGLang~\cite{zheng2024sglang} serve MoE models with expert parallelism. DeepSpeed-MoE~\cite{rajbhandari2022deepspeed}, Tutel~\cite{hwang2023tutel}, and MegaBlocks~\cite{gale2023megablocks} optimize MoE communication and computation, and MegaScale-Infer~\cite{megascale_infer2025} disaggregates attention from experts. Offloading systems~\cite{xue2024moe,cao2024moe,kamahori2024fiddler,hwang2024pregated} target memory-constrained GPUs. KV-cache managers~\cite{kwon2023efficient,vattention2024} and serving schedulers~\cite{yu2022orca,agrawal2024sarathi,zhong2024distserve} are orthogonal to, and composable with, expert replication.

\section{Limitations}
\label{sec:limitations}

\textbf{Layer-level timing.} We time only the routed-expert part of 10 of DeepSeek-V3's 58 MoE layers. Attention, the shared expert, KV-cache reads, and sampling are unaffected by replication, so end-to-end serving gains will be smaller than the layer-level gains reported here. How much smaller depends on the share of total step time spent in the routed experts and their all-to-all, which grows with the number of MoE layers and with slower interconnects. Section~\ref{sec:evaluation} illustrates how the layer-level speedup translates into a full step, but measuring time per output token and throughput in a complete serving engine is needed to quantify the end-to-end effect.

\textbf{Routing proxy.} Our evaluation applies each layer's router to token embeddings rather than to the hidden states of a full forward pass. On Mixtral this overstates skew relative to full-model profiling (Section~\ref{sec:motivation}), so full-model gains on DeepSeek-V3 may also be smaller, all the more because DeepSeek-V3 was trained with auxiliary-loss-free load balancing. With the less skewed Gaussian inputs (Gini 0.37), replication still removes 36--78\% of transfers (Table~\ref{tab:v3_sweep}), which suggests that the qualitative conclusions hold even if the true skew is lower. Capturing routing decisions from full forward passes of DeepSeek-V3, which requires running the complete model across both nodes, would remove this uncertainty.

\textbf{Stationary workloads.} Replicas are selected from profiling batches of the same workload and then held fixed, so we evaluate a stationary workload. Consequently, the online parts of ExpertScaler (EWMA updates, hysteresis, and replica creation and removal) are exercised only in the single-node dispatch study, and replica migration under workload drift is not exercised at all. In production, the hot set changes as the traffic mix changes, and each change triggers new copies whose transfers compete with all-to-all traffic for the same links. Our payback analysis (Section~\ref{sec:cost}) states the condition that drift must satisfy: a hot set has to persist for longer than $R^*$ batches. We do not measure whether real hot sets meet this condition; the lag-1 autocorrelation of Section~\ref{sec:motivation} is weak evidence. Evaluating ExpertScaler on traces with realistic drift, including the interference caused by migration, is the most important next step.

\textbf{Prototype EP runtime.} Each node runs one EP rank that drives its 8 GPUs and executes experts sequentially. Production runtimes use one rank per GPU, which changes both the computation time and the available inter-node bandwidth. Running experts in parallel on each GPU would shorten computation and make steps more communication-bound, while spreading traffic over more ranks changes message sizes and how well the link is used. These effects could raise or lower the relative benefit, so the absolute speedups should be read as specific to our runtime.

\textbf{Confounded regimes.} Our two regimes differ in model (8 vs.\ 256 experts, top-2 vs.\ top-8, different gating), interconnect (NVSwitch vs.\ inter-node links), and level of measurement (dispatch counts vs.\ timed layers). The results therefore cannot attribute the difference to expert count or interconnect alone. Crossing the factors, for example a fine-grained MoE that fits on one node or Mixtral served across nodes, would separate them.

\textbf{Untuned parameters and memory trade-off.} We did not study the sensitivity of the policy to $\alpha$, the hot and cold thresholds, $W$, or $\delta$, and we did not measure how replica memory reduces KV-cache capacity and hence the feasible batch size.

\textbf{Baselines.} We compare only against static EP. For models that fit on one node, tensor parallelism avoids expert-level imbalance altogether, and adaptive placement such as EPLB~\cite{deepseek2025eplb} or CRAFT~\cite{zhao2026craft} is a natural stronger baseline. Because these systems also replicate hot experts, we expect them to capture much of the same benefit in the regimes where replication helps. Simpler controls, replicating the same number of randomly chosen experts or the top-$n$ experts from an oracle profile, would likewise show how much the choice of replicas, rather than replication itself, matters. Our results therefore establish the benefit of replication over no replication, not an advantage of ExpertScaler's policy over prior replication methods. Comparing against tensor parallelism, adaptive placement, and these controls is future work.

\section{Conclusion}
\label{sec:conclusion}

MoE routers send far more tokens to some experts than to others. Under expert parallelism, this skew creates straggler GPUs and, when experts are spread across nodes, heavy cross-node traffic. ExpertScaler addresses both with a simple policy built from standard components. It profiles expert load with an EWMA, replicates persistently hot experts within a memory budget, and serves tokens from local replicas while balancing load, all without modifying the model or its routing decisions.

Our measurements show that the value of replication depends strongly on the regime. Under the same embedding-based routing proxy, the mean routing Gini is 0.18 for 8-expert Mixtral and 0.62 for 256-expert DeepSeek-V3. For Mixtral within an NVSwitch node, few experts are hot enough to replicate and communication is cheap, so the full policy removes at most 4.9\% of cross-GPU dispatches. For DeepSeek-V3 across two nodes, with replicas selected once and held fixed, replication removes 48--72\% of cross-node transfers on real text. It speeds up a stack of 10 routed-expert layers by up to 1.16$\times$ over GPUDirect-TCPXO and 1.89$\times$ over TCP, and by 2.08$\times$ over TCP with more replicas. The gains come from reduced all-to-all time, grow with batch size as communication takes a larger share of each step, and show diminishing returns as more experts are replicated. The cost is moderate: about 10--11~GB per GPU for the real-text policy, recovered within 85--187 batches.

These results suggest a working rule for practitioners: expert replication is most worthwhile for fine-grained MoEs served across nodes on bandwidth-limited interconnects and at large batch sizes, and of little use for small expert counts within a single fast node. The rule rests on layer-level timing, proxy routing, and a comparison against static placement only. Future work should validate it with full-model routing, measure end-to-end serving latency in a production engine, evaluate the online policy and replica migration under drifting workloads, and compare against adaptive placement systems such as EPLB and CRAFT.

\section*{Artifact Availability}
The source code of ExpertScaler and the scripts used in our experiments are available at \url{https://github.com/uwm-se/expert-scaler}.

\bibliographystyle{unsrtnat}
\bibliography{references}

\end{document}